\pdfoutput=1
\input{preamble/main_build.tex}
\documentclass[10pt,twocolumn,letterpaper]{article}
\usepackage[pagenumbers]{cvpr}
\renewcommand{\ttdefault}{cmtt}

\usepackage{amsmath,amsfonts,bm}

\def\figref#1{Fig.~\ref{#1}}

\def\secref#1{Sec.~\ref{#1}}

\def\tabref#1{Tab.~\ref{#1}}

\def\eqref#1{equation~\ref{#1}}

\def\1{\bm{1}}

\DeclareMathAlphabet{\mathsfit}{\encodingdefault}{\sfdefault}{m}{sl}
\SetMathAlphabet{\mathsfit}{bold}{\encodingdefault}{\sfdefault}{bx}{n}

\usepackage{amsfonts}
\usepackage{longtable}
\usepackage{array}
\usepackage{float}
\newcommand{\ourmethodshort}{\texorpdfstring{\mbox{ContrastFlow}}{ContrastFlow}}

\usepackage{multirow}
\usepackage{colortbl}
\usepackage{makecell}
\usepackage{algorithm}
\usepackage{algpseudocode}
\renewcommand{\ttdefault}{cmtt}
\definecolor{cvprblue}{rgb}{0.21,0.49,0.74}
\definecolor{oursgreen}{HTML}{E1FEE1}
\usepackage{xr-hyper}
\usepackage[pagebackref,breaklinks,colorlinks,allcolors=cvprblue]{hyperref}
\makeatletter
\newcommand*{\addFileDependency}[1]{\typeout{(#1)}\@addtofilelist{#1}\IfFileExists{#1}{}{\typeout{No file #1.}}}
\makeatother
\newcommand*{\myexternaldocument}[1]{\externaldocument[][nocite]{#1}\addFileDependency{#1.tex}\addFileDependency{#1.aux}}
\usepackage{amsmath,booktabs,array,graphicx,float,xcolor}
\usepackage{enumitem}
\usepackage{tcolorbox}
\tcbuselibrary{skins,breakable}
\usepackage{tikz}
\usetikzlibrary{arrows.meta,positioning,calc}
\usepackage[nameinlink,noabbrev,capitalize]{cleveref}

\def\confName{CVPR}
\def\confYear{2027}

\title{Improving Generalist Policies via Contrastive Flow at Test-Time}

\author{
Dwip Dalal$^{1*}$ \quad Chahit Jain$^{1*}$ \quad Aditya Potnis$^{1}$ \quad Paul Pamichev$^{1}$ \\
Yanlin Chen$^{2}$ \quad Svetlana Lazebnik$^{1\dagger}$ \quad Unnat Jain$^{3\dagger}$ \\[0.4em]
$^{1}$University of Illinois Urbana-Champaign \quad $^{2}$Apple \quad $^{3}$University of California, Irvine \\[0.2em]
{\small $^{*}$Equal contribution \quad $^{\dagger}$Equal advising}
}

\ifdefined\cfcombined\renewcommand*{\myexternaldocument}[1]{}
\usepackage{adjustbox}
\usepackage{placeins}
\makeatletter
\AtBeginDocument{%
  \let\cf@realenddocument\enddocument
  \def\enddocument{\begingroup\gdef\cfpaperdone{}}%
  \def\cfrestoreenddocument{\let\enddocument\cf@realenddocument}%
}
\makeatother
\fi

\myexternaldocument{supplementary}

\begin{document}

\maketitle

\begin{abstract}
Generalist robot policies often generate actions that follow the action distribution learned in the training scenes, even when the current observation differs. We make an interesting observation: such a policy already localizes the action-relevant visual regions in its text-to-vision attention, yet the generated actions remain under-conditioned on those regions. To ground the actions in these regions, we propose \ourmethodshort{}, a test-time method that needs no additional training and no auxiliary models. \ourmethodshort{} masks the attended visual tokens to obtain a negative reference from the policy itself, and amplifies the contrast between the velocity predictions with and without those tokens during flow integration. We show that \ourmethodshort{} substantially improves the vision-language-action model $\pi_{0.5}$ and the world action model Cosmos3 on the out-of-distribution tests of LIBERO-PRO and the 120 tasks of RoboLab in simulation. In real-world evaluations across four fine-grained manipulation tasks, our method improves the performance of five models ($\pi_{0.5}$, MolmoAct2, Anchor-Align, Cosmos3-Edge, and Qwen-GR00T) spanning three architectures while incurring minimal inference overhead. We further show, through a detailed analysis, that \ourmethodshort{} shifts action plans toward the target and reduces their variance by about half. Project Page: \url{contrastflow.github.io}
\vspace{-8pt}%
\end{abstract}

\section{Introduction}

\begin{figure}[t]
    \centering
    \includegraphics[width=\linewidth]{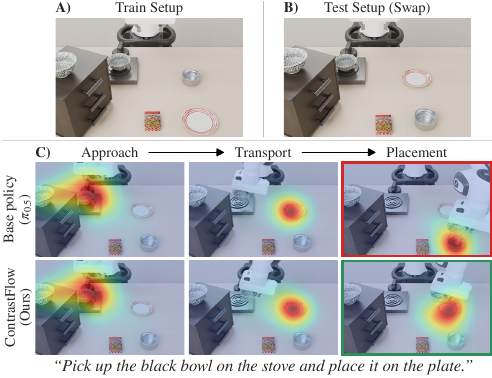}
    \captionsetup{skip=5pt}%
    \caption{\textbf{Rollouts under distribution shift.} A)~Train setup. B)~Test setup, with the plate and the ramekin swapped. C)~The base policy ($\pi_{0.5}$) and \ourmethodshort{} during approach, transport, and placement, with the text-to-vision attention as heatmaps. Red and green frames mark failure and success. In both rows, the attention tracks the subgoal, the current step of the task, i.e., the bowl during approach and the plate during transport. During placement, the base policy carries the bowl to the plate's training location, while \ourmethodshort{} moves it to the new location.}
    \label{fig:qualitative}
    \vspace{-6pt}%
\end{figure}

Generalist robot policies~\citep{intelligence2025pi05,nvidia2026cosmos3} are meant to operate in scenes outside the training distribution. Consider the scene in \figref{fig:qualitative} with a number of objects arranged on a tabletop: a black bowl on a stove, a plate, and distractors such as a ramekin, a cookie box, and a second bowl. Suppose that we finetune the popular vision-language-action (VLA) model $\pi_{0.5}$~\citep{intelligence2025pi05} for a robot arm to pick up the black bowl and place it on the plate, using the training setup in \figref{fig:qualitative}A. Then, at test time, we swap the positions of the plate and the ramekin, as shown in \figref{fig:qualitative}B. This creates a \emph{distribution shift}~\citep{quinonero2009dataset,koh2021wilds}. It turns out that the $\pi_{0.5}$ policy, just like most state-of-the-art generalist policies, is not robust to this kind of shift: as shown in \figref{fig:qualitative}C, the generated action is still directed toward the plate's training location, and the policy carries the bowl to the wrong object, the ramekin, which now occupies this location. 

One might think that the failure in the swapped scene is due to poor visual localization. However, examination of the text-to-vision attention patterns of the policy reveals that it follows the task, shifting from the bowl to the plate at its new location, even when the generated action is directed toward its old training location. \textbf{We observe that today's generalist policies tend to localize the action-relevant visual regions, yet the generated actions remain under-conditioned on those regions.}

\begin{figure}[t]
    \centering
    \includegraphics[width=\linewidth]{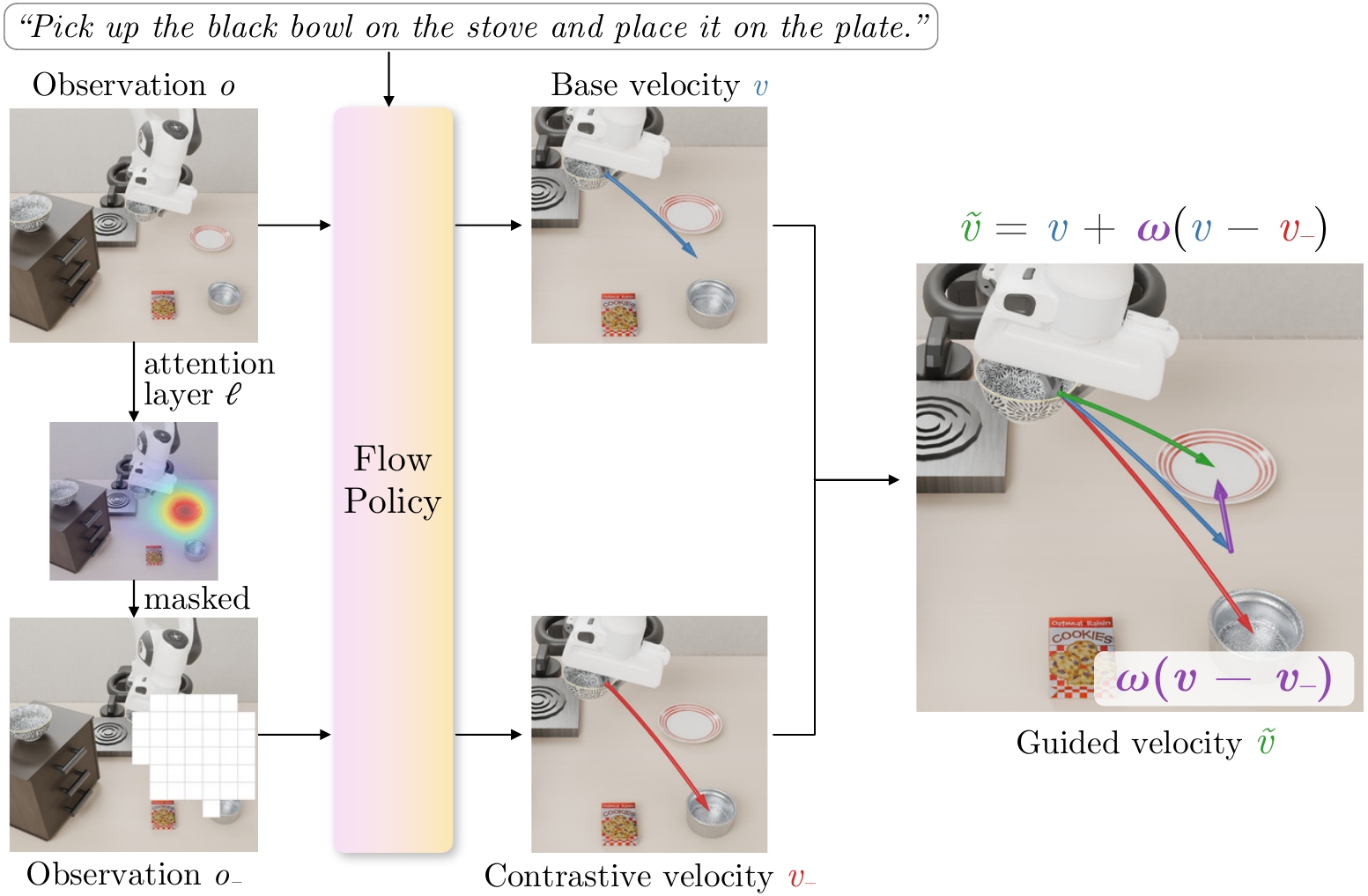}
    \caption{\textbf{Overview of \ourmethodshort{}.} Given the instruction, the flow policy predicts the base velocity $v$ from the observation $o$ and the contrastive velocity $v_{-}$ from $o_{-}$, in which the most attended visual tokens at layer $\ell$ are masked (white squares). The guided velocity $\tilde{v}$ adds the scaled contrast $\omega(v - v_{-})$ to $v$, where $\omega$ is the guidance strength. The attention lies on the plate, yet $v$ is still directed toward the plate's training location, and $v_{-}$ even more so, whereas $\tilde{v}$ is directed toward the plate.}
    \label{fig:pipeline}
\end{figure}

To address this, we propose \ourmethodshort{}, a test-time method for generalist robot policies that leverages their attention patterns to strengthen the conditioning of the generated actions on vision. Recent generalist policies generate actions by flow matching, integrating a predicted action velocity~\citep{lipman2023flow,liang2025mot}. Such policies condition action generation on vision, either through the latents of a vision-language model (VLM), as in the VLA $\pi_{0.5}$, or by attending to visual latents of a video generation stream, as in the world action model (WAM) Cosmos3~\citep{nvidia2026cosmos3}.
As shown in \figref{fig:pipeline}, \ourmethodshort{} guides the action generation of a policy during flow integration using a \emph{negative reference} constructed by masking the action-relevant visual latents using the text-to-vision attention pattern obtained from the policy itself. The same frozen policy predicts the base velocity from the original observation and the \emph{contrastive velocity}, our negative reference, from the masked one. This is motivated by our earlier observation that the policy's text-to-vision attention localizes the action-relevant visual regions. Through the contrastive mechanism, masking the high-attention regions strengthens the conditioning of actions on those regions.

\ourmethodshort{} builds on guidance, a well-established way to improve image and video generation. Classifier-free guidance (CFG)~\citep{ho2022classifier} strengthens the conditioning of a generative model by amplifying the difference between its conditional prediction and an unconditional one, learned by randomly dropping the condition during training. Generalist robot policies, however, are typically not trained this way and lack an unconditional branch for action generation. One of the strengths of \ourmethodshort{} is that it does not need separate unconditional training: its negative reference comes from the frozen policy itself. Furthermore, we find that \ourmethodshort{} complements CFG in our RoboLab experiments with Cosmos3~\citep{nvidia2026cosmos3} (\secref{subsec:simulation}).

In our experiments, \ourmethodshort{} consistently improves both $\pi_{0.5}$ and Cosmos3 policies on simulation benchmarks LIBERO-PRO~\citep{zhou2026liberoprorobustfairevaluation} and RoboLab-120~\citep{yang2026robolab}, as well as four real-world contact-rich manipulation tasks that require fine alignment under distribution shift, while keeping its inference latency close to that of the base policy. We also show that \ourmethodshort{} shifts the action plans toward the target and concentrates them, reducing both their bias and their variance, and that each reduction raises success.

\section{Related Work}\label{sec:related}

\noindent\textbf{Imitation learning and visual grounding.} It has been shown that imitation learning does not guarantee that generated actions are \emph{visually grounded}, that is, conditioned on the action-relevant visual regions~\citep{dehaan2019causal,xing2025shortcut}. When the scene changes, a policy that relies on a \emph{behavior prior}, the action distribution learned in the training scenes, generates the action that suited the training scene~\citep{zhou2026liberoprorobustfairevaluation}. Finetuning on every new scene is impractical, so in this work we ask how to better ground a generalist policy's actions in the action-relevant visual regions at test time.
\medskip

\noindent\textbf{Flow-based generalist robot policies.}
Flow matching and rectified flow enable continuous action generation~\citep{lipman2023flow,liu2023rectified}, often using diffusion transformer (DiT) architectures to predict action velocity fields conditioned on vision and language. The VLA models $\pi_0$, $\pi_{0.5}$, and MolmoAct2 use transformer-based flow-matching action experts conditioned on representations from pretrained vision-language model (VLM) backbones~\citep{black2024pi0,intelligence2025pi05,fang2026molmoact2}. StarVLA provides modular VLM-action expert architectures, \eg Qwen-GR00T, which couples a Qwen VLM with a DiT-based flow-matching action expert~\citep{community2026starvla}. Anchor-Align is a finetuning method for VLAs that provides richer VLM features~\citep{dalal2026anchoralign} and can be coupled with any base VLA model, for example, Qwen-GR00T. Cosmos3, a world action model, uses a DiT generator to jointly denoise future video frames and robot actions~\citep{nvidia2026cosmos3}.
\ourmethodshort{} is a test-time method that applies to all of these architectures.
\medskip

\noindent\textbf{Guidance for image generation.} CFG improves conditional generation by combining conditional and unconditional predictions~\citep{ho2022classifier}. Beyond unconditional references, prior work derives negative references from weaker models or modified conditioning~\citep{karras2024autoguidance,armandpour2023perpneg,desai2025answer,han2026cdg}. Self-Attention Guidance (SAG) selectively blurs attended regions of noisy samples~\citep{hong2023sag}, while Perturbed-Attention Guidance (PAG) replaces selected self-attention maps with identity matrices to degrade structural information~\citep{ahn2024pag}. These methods improve image quality or adherence to the text prompt. Unlike them, \ourmethodshort{} strengthens the adherence of robot actions to the visual observation. Instead of the model, the noisy image, or the text prompt, it degrades the visual input.
\medskip

\vspace{-10pt}

\noindent\textbf{Guidance for generalist robot policies.}
Recent works aim to improve the robustness and reliability of generalist robot policies~\citep{nguyen2026sdn,ke2026reach,wu2025pcd,dalal-etal-2026-mllms, tang2026improving,zhang2026cofactvla,feng2026unified,feng2026tempo}. Action Coherence Guidance (ACG) adapts PAG~\citep{ahn2024pag} to improve the temporal coherence of action chunks through degraded velocity predictions~\citep{park2025acg}. Policy Contrastive Decoding (PCD) contrasts action distributions under original and object-masked observations~\citep{wu2025pcd}. PCD selects the objects to mask in the first frame, either from human prompts or a detector, tracks and inpaints them, and reweights the policy's output actions rather than the velocity field. Counterfactual Action Guidance (CAG) contrasts language-conditioned and language-unconditioned predictions at the action level~\citep{fang2026cag}, which strengthens the instruction and leaves the visual conditioning unchanged. Target-Agnostic Guidance (TAG) calibrates the policy with target-erased training images and guides it with a fixed background-only or black reference~\citep{zhou2026tag}. KNOWS~\citep{park2026knows} improves VLA safety through attention-guided collision avoidance. In contrast, \ourmethodshort{} takes the negative reference from the policy's own text-to-vision attention, refreshed with the current subgoal at every replanning step, and guides the action velocity field with the resulting contrast. Unlike PCD and TAG, which remove the target object from the observation, it needs neither auxiliary models to localize the object, which add inference cost, nor additional training for each policy. 

\section{Attention-Masked Contrastive Flow}\label{sec:method}

\noindent\textbf{Overview.}
This section presents \ourmethodshort{} (\figref{fig:pipeline}), which guides the actions of a frozen policy at test time toward the
action-relevant visual regions that the policy already localizes, strengthening their conditioning on vision.
The policy's action expert (\secref{subsec:prelim}) makes two velocity
predictions at the same noisy action chunk: from the original observation
and the negative reference. During flow
integration, we add their contrast, scaled by the guidance strength, to the
original prediction (\secref{subsec:ceg}). We compute the masked regions
from the text-to-vision attention at each replanning step
(\secref{subsec:attention-extraction}).

\label{sub:3.1}
\noindent\subsection{Preliminaries}\label{subsec:prelim}
We consider Mixture-of-Transformers (MoT)-style
policies~\citep{liang2025mot}, such as
$\pi_{0.5}$~\citep{intelligence2025pi05}, Cosmos3~\citep{nvidia2026cosmos3},
MolmoAct2~\citep{fang2026molmoact2}, and StarVLA~\citep{community2026starvla},
which consist of two transformer
towers bridged through attention: a vision-language tower, initialized from
a pretrained VLM (\eg PaliGemma~\citep{beyer2024paligemma} in $\pi_{0.5}$),
and an action tower, the action expert $v_\theta$, that generates actions by
flow matching. 

The observation $o=(I,L,q)$ comprises the camera images $I$, the language
instruction $L$, and the robot state $q$. The vision-language tower
encodes $I$ and $L$ into visual and text tokens, whose hidden states we
denote by $C$; $q$ enters as additional tokens of either tower, depending
on the model. The action expert is conditioned on the vision-language
tower through attention: given the noisy action chunk
$A^\tau\in\mathbb{R}^{H\times d_a}$, with action horizon $H$ and action
dimension $d_a$, and the flow time $\tau\in[0,1]$, it attends to $C$ and
predicts the
velocity $v_\theta(A^\tau,\tau\mid C,q)$. Since $C$ is computed from $o$,
we write this velocity as $v_\theta(A^\tau,\tau,o)$. In training, the
noisy chunk is the interpolant $A^\tau=\tau A^1+(1-\tau)A^0$ between noise
$A^0\sim\mathcal{N}(0,\mathbf{I})$ and a clean chunk $A^1$. At inference,
starting from $A^0$, we obtain the action chunk $A^1$ with $K$ Euler steps
of size $\Delta\tau=1/K$, where $\tau_k=k/K$ for $k=1,\ldots,K$:
\begin{equation}
\label{eq:euler}
A^{\tau_{k}} = A^{\tau_{k-1}}
+ \Delta\tau\,v_\theta(A^{\tau_{k-1}},\tau_{k-1},o).
\end{equation}

\begin{table*}[t]\centering
\caption{\textbf{Success rates (\%) on (A) RoboLab-120 and (B) LIBERO-PRO.}
\ourmethodshort{} improves $\pi_{0.5}$ and Cosmos3 across all task difficulties
and position-swap suites. $\Delta$ reports the gain (\%) over the
corresponding base policy. $^{\star}$Requires additional training.}
\label{tab:main}
\footnotesize\setlength{\tabcolsep}{4.5pt}
\setlength{\aboverulesep}{0pt}\setlength{\belowrulesep}{0pt}\renewcommand{\arraystretch}{1.15}
\begin{tabular}{ll cccc|ccccc}
\toprule
\multirow{2}{*}[-2pt]{\textbf{Method}} &
\multirow{2}{*}[-2pt]{\textbf{Key Technique}} &
\multicolumn{4}{c|}{\textbf{(A) RoboLab-120}} &
\multicolumn{5}{c}{\textbf{(B) LIBERO-PRO}}\\
\cmidrule(lr){3-6}\cmidrule(l){7-11}
& & \textbf{Simple} & \textbf{Moderate} & \textbf{Complex} & \textbf{Overall}
  & \textbf{Spatial} & \textbf{Obj} & \textbf{Goal} & \textbf{Long} & \textbf{Overall}\\
\midrule
\multicolumn{11}{c}{Vision Language Action Model ($\pi_{0.5})$~\cite{intelligence2025pi05}}\\
\midrule
Base policy & & 30.6 & 27.2 & 13.5 & 27.1 & 50.0 & 17.8 & 34.4 & 5.2 & 26.9\\
ACG~\cite{park2025acg} & \textit{Temporal-Attention Perturbation}
& 28.1 & 22.8 & 12.4 & 24.2 & 52.0 & 20.4 & 30.0 & 6.6 & 27.3\\
CAG~\cite{fang2026cag} & \textit{Language-Conditioned Action Contrast}
& 34.2 & 30.3 & \textbf{25.3} & 31.7 & 49.2 & 15.2 & 26.4 & 1.0 & 23.0\\
TAG$^{\star}$~\cite{zhou2026tag} & \textit{Classifier-Free Guidance}
& 29.1 & 25.9 & 17.1 & 26.3 & 50.6 & 21.8 & 30.4 & 10.2 & 28.3\\
PCD~\cite{wu2025pcd} & \textit{Action-Distribution Reweighting}
& 30.6 & 30.8 & 14.1 & 28.3 & 52.2 & 17.0 & 35.8 & 8.6 & 28.4\\
\rowcolor{oursgreen}\textbf{\ourmethodshort{}} & \textit{Attention-Contrastive Guidance}
& \textbf{35.5} & \textbf{34.4} & \textbf{25.3} & \textbf{33.7} & \textbf{56.0} & \textbf{24.0} & \textbf{40.6} & \textbf{11.8} & \textbf{33.1}\\
{\footnotesize$\Delta$ Success} &
& {\footnotesize $+4.9$} & {\footnotesize $+7.2$} & {\footnotesize $+11.8$} & {\footnotesize $+6.6$} & {\footnotesize $+6.0$} & {\footnotesize $+6.2$} & {\footnotesize $+6.2$} & {\footnotesize $+6.6$} & {\footnotesize $+6.2$}\\
\midrule
\multicolumn{11}{c}{World Action Model (Cosmos3)~\cite{nvidia2026cosmos3}}\\
\midrule
Base policy & & 40.6 & 35.4 & 25.3 & 36.8 & 41.0 & 12.4 & 19.6 & 3.4 & 19.1\\
\rowcolor{oursgreen}\textbf{\ourmethodshort{}} & \textit{Attention-Contrastive Guidance}
& \textbf{45.5} & \textbf{36.7} & \textbf{32.9} & \textbf{40.8} & \textbf{45.2} & \textbf{23.4} & \textbf{23.2} & \textbf{3.8} & \textbf{23.9}\\
{\footnotesize$\Delta$ Success} &
& {\footnotesize $+4.9$} & {\footnotesize $+1.3$} & {\footnotesize $+7.6$} & {\footnotesize $+4.0$} & {\footnotesize $+4.2$} & {\footnotesize $+11.0$} & {\footnotesize $+3.6$} & {\footnotesize $+0.4$} & {\footnotesize $+4.8$}\\
\bottomrule
\end{tabular}
\end{table*}

\subsection{Attention-Contrastive Guidance}\label{subsec:ceg}
\label{sub:3.2}

Let $M$ be the attention score matrix that scores each visual token by the instruction's attention to it (further detailed in \secref{subsec:attention-extraction}), and $\rho$ the masking ratio, the fraction of visual tokens to withhold.
We zero the input embeddings of the
top-$\rho$ fraction of visual tokens ranked by $M$, which yields the masked images $I_-$. We evaluate the policy twice at the same noisy action chunk $A^\tau$
and flow time $\tau$:
\begin{equation}
\label{eq:cf-family}
v=v_\theta(A^\tau,\tau,(I{,}L{,}q));\;
v_-=v_\theta(A^\tau,\tau,(I_-{,}L{,}q)).
\end{equation}
Their difference $G:=v-v_-$ is the contrast: the change in the
predicted velocity due to the selected evidence alone. At every
guided step, we replace the velocity in \eqref{eq:euler} by
\begin{equation}
\label{eq:ceg}
v_{\text{\ourmethodshort}}
=v + \omega\,G,
\end{equation}
where the scalar $\omega\ge0$ is the guidance strength and $\omega=0$
recovers the unguided policy. App.~\ref{app:contrast-derivation} interprets the contrast through Tweedie's
formula~\citep{efron2011tweedie}.

\subsection{Attention Extraction}\label{subsec:attention-extraction}
\label{sub:3.3}

At each replanning step, we compute $M$ from the text-to-vision attention of
the vision-language tower. Let $\alpha_{\ell,h,j,i}$ be the attention weight
from instruction token $j\in L$ to visual token $i$ of a camera image, at
layer $\ell$ and head $h$. We average over the $N_h$ heads and the
instruction tokens at a fixed layer $\ell^{\star}$ and filter the result:
\vspace{-5pt}
\begin{equation}
\label{eq:attention-score}
\bar\alpha_i=\frac{1}{N_h\,|L|}\sum_{h=1}^{N_h}\sum_{j\in L}
\alpha_{\ell^{\star},h,j,i},
\qquad
M=\mathcal{F}(\bar\alpha),
\end{equation}
\vspace{-5pt}

\noindent where $\bar\alpha$ arranges the scores $\bar\alpha_i$ of the image's tokens
on its grid and $\mathcal{F}$ is the sink filter described below. 

\vspace{5pt}
\noindent\textbf{Attention sink removal.}
The mean scores $\bar\alpha$ are not yet a usable ranking: a few visual
tokens, known as attention sinks~\citep{xiao2024streamingllm,darcet2024registers,kang2025sink}, receive a large share of the attention regardless of
the scene, and ranking tokens by raw attention would select these sinks rather than the
evidence. We construct the filter $\mathcal{F}$ from two properties of sinks.
First, some sinks sit at the same grid positions across tasks and layers, and
are therefore independent of the content; we identify these positions once per camera on a small set and discard their attention.
Second, we detect the remaining sinks in $\bar\alpha$ itself by spatial isolation: attention on an object rises and falls smoothly over adjacent tokens, whereas a sink is a single bright token among
dark neighbors. We replace each isolated spike by the mean of its
neighbors. This process is automatic and needs no model-specific calibration. 

\vspace{-5pt}

\section{Simulation Experiments}\label{sec:experiments}

\noindent\textbf{Overview.}
This section presents our evaluation of \ourmethodshort{} with two policies,
$\pi_{0.5}$ and Cosmos3, on the RoboLab-120 and LIBERO-PRO simulation benchmarks (\tabref{tab:main}).
\secref{subsec:exp-setup} describes the benchmarks and implementation details.
\secref{subsec:simulation} compares \ourmethodshort{} with the base policies
and prior guidance methods, and \secref{subsec:hyperparameter} studies the
guidance strength and the masking ratio. Finally, to understand why \ourmethodshort{} works, \secref{subsec:attention-analysis} tests whether the masked regions follow the subgoal and whether masking them is necessary, and \secref{subsec:analysis} examines how \ourmethodshort{} changes the bias and variance of the action plans.

\subsection{Experimental Setup}\label{subsec:exp-setup}

\noindent\textbf{RoboLab-120}~\citep{yang2026robolab} is a manipulation benchmark that tests \textit{zero-shot task
generalization}. It evaluates policies trained on real-world data in a
high-fidelity simulation without co-training on simulated data, so every
scene, object layout, and rendering is new to the policy. Its policy rankings match those of the real-world RoboArena
benchmark~\citep{atreya2025roboarena} for four policies, so it serves as a
proxy for real-world quality. Its 120 tasks,
from pick-and-place to stacking, unstacking, and sorting, average nine
objects and two subtasks each. They span three difficulty levels (simple,
moderate, and complex) and three competency axes: visual (recognizing objects
by color, semantic category, and size), relational (spatial, numerical, and
temporal relations), and procedural (affordances and
reorientation).

\noindent\textbf{LIBERO-PRO}~\citep{zhou2026liberoprorobustfairevaluation}
is a manipulation benchmark whose position-swap suites test out-of-distribution
generalization under a behavior prior induced by training. The four suites
follow LIBERO~\citep{liu2023libero}: \emph{Spatial} places the same objects in
different layouts, \emph{Object} (Obj) changes the object to pick, \emph{Goal}
changes the goal in a fixed scene, and \emph{Long} chains several subtasks into
long-horizon tasks. Each suite swaps the positions of two or more objects, while the
instruction and the image still identify the target. Success therefore
depends on whether the action is grounded in the current evidence rather than
in the prior.

\noindent\textbf{Implementation details.} We evaluate $\pi_{0.5}$-DROID zero-shot on RoboLab-120. We run
10 episodes per task (1,200 rollouts per method) and use one fixed
\ourmethodshort{} configuration for every task. For $\pi_{0.5}$, \ourmethodshort{}
masks the top $\rho=15\%$ of visual tokens in both cameras and guides with
$\omega=1$ on RoboLab-120 and $\omega=2$ on LIBERO-PRO. For Cosmos3, it
guides with $\omega=1$ and masks $\rho=30\%$ on RoboLab-120, and guides with
$\omega=3$ and masks $\rho=5\%$ on LIBERO-PRO. Additional details are in
App.~\ref{app:implementation}.

\subsection{Quantitative Results}
\label{subsec:simulation}

\noindent\textbf{\ourmethodshort{} improves task completion on RoboLab-120.}
Tab.~\ref{tab:main}(A) shows results on RoboLab-120, which tests whether a
policy can complete tasks it has never seen, in scenes and object layouts that
are new to it. Across various tasks, such as pick-and-place, stacking,
unstacking, and sorting, \ourmethodshort{} matches or exceeds every baseline at each
difficulty level and raises the success of $\pi_{0.5}$ from $27.1\%$ to
$33.7\%$. The gain grows with difficulty, from $4.9\%$ on simple to
$11.8\%$ on complex tasks. The results indicate that grounding the generated
actions in the attended visual regions lets the policy complete unseen tasks
more reliably.

\vspace{5pt}
\noindent\textbf{\ourmethodshort{} overcomes memorization on LIBERO-PRO.}
\tabref{tab:main}(B) shows results on the four position-swap suites of
LIBERO-PRO, which exchange the positions of two or more objects in the training
scenes. The instruction does not change, so a policy that memorized where
objects lie replays the training trajectory toward the old
position~\citep{zhou2026liberoprorobustfairevaluation}. \ourmethodshort{}
improves both policies on every suite: it raises the success of $\pi_{0.5}$
from $26.9\%$ to $33.1\%$, above every baseline on each suite, and raises
Cosmos3 from $19.1\%$ to $23.9\%$, nearly doubling its success on the object
suite. In \figref{fig:qualitative}C, after the plate and ramekin swap, the base policy carries the bowl to the plate's training location,
while \ourmethodshort{} follows the attention to the plate's new location. The
results indicate that the attention already finds the moved target, and the
contrast turns it into actions that follow the current scene rather than the
behavior prior.

\vspace{5pt}
\noindent\textbf{\ourmethodshort{} is complementary to classifier-free guidance.}
The Cosmos3 rows of Tab.~\ref{tab:main}(A) use the released Cosmos3
sampler, which already applies CFG to the language instruction. CFG contrasts
the prediction with one made without the instruction, whereas
\ourmethodshort{} keeps the instruction and withholds the attended visual
regions, so the two strengthen different parts of the conditioning. Adding
\ourmethodshort{} improves Cosmos3 at every difficulty level, with the largest
gain on complex tasks, and raises its success from $36.8\%$ to $40.8\%$. This indicates \ourmethodshort{} complements
instruction-based guidance (App.~\ref{app:cfg}).

\subsection{Hyperparameter Study}\label{subsec:hyperparameter}
\begin{figure}[t]
    \centering
    \includegraphics[width=\linewidth]{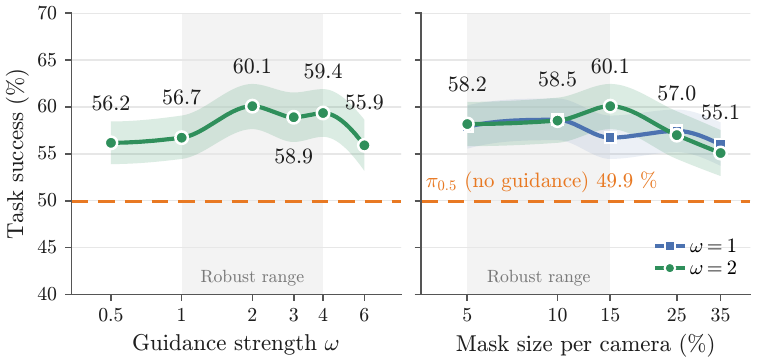}
    \caption{Hyperparameter study of \ourmethodshort{} with $\pi_{0.5}$ on a subset of LIBERO-PRO. Success is shown versus the guidance strength $\omega$ (left) and the masking ratio $\rho$ per camera (right). \ourmethodshort{} improves success over a wide range of guidance strengths and masking ratios.}
    \label{fig:pi05-sensitivity}
\end{figure}

\ourmethodshort{} has two main hyperparameters, the guidance strength $\omega$ and the masking ratio $\rho$. \figref{fig:pi05-sensitivity} shows their effect on the success of $\pi_{0.5}$ on $22$ LIBERO-PRO tasks. We leave out the tasks on which $\pi_{0.5}$ had near-zero success, since such tasks carry little signal for comparing settings. The $22$ tasks span all four suites with $50$ trials per task. In both panels, the dashed line is the base policy, $\pi_{0.5}$ without guidance, and the gray region is the robust range.

\begin{figure*}[t]
\centering
\captionsetup[subfigure]{labelformat=simple}\renewcommand{\thesubfigure}{(\alph{subfigure})}
\begin{subfigure}[t]{0.85\textwidth}
\vspace{0pt}
\includegraphics[width=\linewidth,height=82.22625bp]{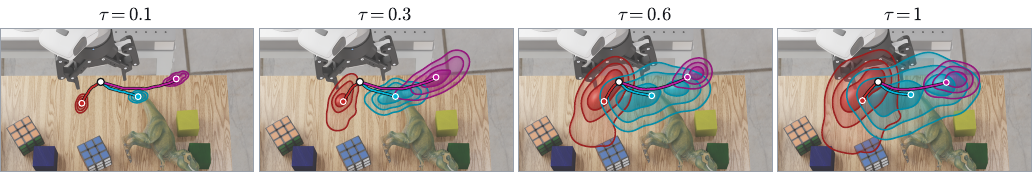}\par
\vspace{4bp}%
\caption{}\label{fig:denoising}
\end{subfigure}%
\begin{subfigure}[t]{0.15\textwidth}
\vspace{0pt}
\includegraphics[width=\linewidth]{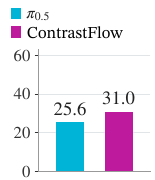}
\caption{}\label{fig:study-spread-performance}
\end{subfigure}
\caption{\ourmethodshort{} shifts action plans toward the target and reduces their spread.
(a) Prompt: ``Pick up the yellow cube.'' During flow generation, guided plans (magenta) move toward the yellow block
and have less spread than the base (cyan) and masked (red) predictions. Lines show
planned gripper trajectories; shells show their sampled distributions.
(b) \ourmethodshort{} also improves task success over the base policy.
Sampling and evaluation details are in App.~\ref{app:contraction-protocol} and~\ref{app:contraction-shrink}.}
\label{fig:denoising-study}
\end{figure*}

\noindent\textbf{Guidance strength.} \figref{fig:pi05-sensitivity} (left) plots success as $\omega$ varies from $0.5$ to $6$. \ourmethodshort{} improves success over the base policy at every $\omega$ shown and stays near its best across the robust range. We make similar observations on the real robot, where the same value for $\omega$ works across all four tasks and model families.

\noindent\textbf{Masking ratio.} \figref{fig:pi05-sensitivity} (right) plots success as $\rho$ per camera varies from $5\%$ to $35\%$, for $\omega=1$ (blue) and $\omega=2$ (green). We stop at $\rho=35\%$: larger masks withhold a large portion of the image, so the masked prediction no longer isolates the attended evidence. With both values of $\omega$, \ourmethodshort{} improves success over the base policy at every $\rho$ shown and stays near its best across the robust range. The robust ranges also carry across benchmarks: with the same masking ratio ($\rho=15\%$) and $\omega$ inside its robust range, \ourmethodshort{} improves $\pi_{0.5}$ on LIBERO-PRO and RoboLab-120 (\tabref{tab:main}).

\subsection{Attention Analysis}\label{subsec:attention-analysis}

In this and the next section, we aim to understand why \ourmethodshort{} improves performance. Recall from Fig. 2 that our contrastive mechanism strengthens the conditioning of the policy on the masked regions; therefore, we ask what is special about these regions. 

\vspace{5pt}
\noindent\textbf{Is the policy's attention on task-relevant objects, and does it follow subgoals?}
\looseness=-1 \ourmethodshort{} masks the most attended visual tokens, so we test whether
this attention focuses on task-relevant objects. A task usually has several subgoals, and a region that matters for one need not matter for the next. So a policy that follows the task-relevant objects should shift its attention from the object to the destination as the rollout progresses. \tabref{tab:attention-subgoal} measures attention mass~\citep{wang2020scorecam,attwarp2025} on task-relevant objects for RoboLab-120 with the $\pi_{0.5}$ base policy and with \ourmethodshort{}.  Specifically, we report the attention mass on the 
object to pick, the destination, and unrelated objects before the grasp
(approach) and after it (transport). As a reference, on the same frames, we replace the
instruction with a no-task caption that names the object to pick and the
destination without the task (``The black bowl and the plate''). With the view and the
object words held fixed, only the task differs, which makes this a strong
control.

As we can see from \tabref{tab:attention-subgoal}, both policies raise their attention on the object to pick during approach ($1.27\times$ for $\pi_{0.5}$ and $1.30\times$ for \ourmethodshort{}) and on the destination during transport ($1.41\times$ for both). The masked regions are thus task-relevant and shift with the subgoal. The two policies have a very similar attention pattern, yet \ourmethodshort{} raises the success of $\pi_{0.5}$ by $+6.6\%$ (\tabref{tab:main}) through stronger conditioning of the actions on the attended regions. Additional analysis of rollouts with correct attention but incorrect actions is in App.~\ref{app:localization}. 

\begingroup\setlength{\intextsep}{6pt plus 3pt}
\begin{table}[t]%
\centering
\scriptsize
\caption{Attention mass of the base policy ($\pi_{0.5}$) and ContrastFlow on each object, relative to the no-task caption, during approach and transport. In both cases, attention follows the subgoal. The success of each policy on RoboLab-120 (\tabref{tab:main}) is in brackets.}
\label{tab:attention-subgoal}
\setlength{\tabcolsep}{2.4pt}
\begin{tabular*}{\linewidth}{@{\extracolsep{\fill}}lcccc@{}}
\toprule
& \multicolumn{2}{c}{$\pi_{0.5}$ ($27.1\%$)} & \multicolumn{2}{c@{}}{ContrastFlow ($33.7\%$)} \\
\cmidrule(lr){2-3}\cmidrule(l){4-5}
Attention on & Approach & Transport & Approach & Transport \\
\midrule
\textcolor{gray}{No task} & \textcolor{gray}{$1.00$} & \textcolor{gray}{$1.00$} & \textcolor{gray}{$1.00$} & \textcolor{gray}{$1.00$} \\
Object to pick & $\mathbf{1.27}$ & $0.93$ & $\mathbf{1.30}$ & $0.91$ \\
Destination & $1.02$ & $\mathbf{1.41}$ & $0.98$ & $\mathbf{1.41}$ \\
Unrelated objects & $1.01$ & $0.95$ & $1.02$ & $0.95$ \\
\bottomrule
\end{tabular*}
\vspace{-12pt}%
\end{table}
\endgroup

\vspace{5pt}

\noindent\textbf{Which visual tokens matter for task success?}
To test whether masking these task-relevant regions is necessary, we vary
the tokens that $\pi_{0.5}$ masks on LIBERO-PRO. We keep the configuration from
\tabref{tab:main}, including the mask size ($\rho=15\%$).
We compare the \ourmethodshort{} mask with uniformly random tokens and the
lowest-attention tokens. With the same mask size, random and lowest-attention tokens yield success
rates close to or below the base policy (\tabref{tab:mask-controls-lp}; extended in
App.~\ref{app:analysis}). The results indicate that
the gain comes from masking the regions that the instruction attends to, not
from masking any region.

\begingroup\setlength{\intextsep}{3pt plus 3pt}%
\begin{table}[H]
\centering
\scriptsize
\caption{Mask selection study of \ourmethodshort{} with $\pi_{0.5}$ on LIBERO-PRO. Success (\%) on the four position-swap suites.}
\label{tab:mask-controls-lp}
\setlength{\tabcolsep}{3.5pt}
\begin{tabular}{@{}lccccc@{}}
\toprule
Mask selection & Spatial & Object & Goal & Long & Overall \\
\midrule
Base policy (no masking) & $50.0$ & $17.8$ & $34.4$ & $5.2$ & $26.9$ \\
\midrule
Lowest attention & $51.0$ & $17.0$ & $26.0$ & $6.0$ & $25.0$ \\
Random tokens & $52.2$ & $19.6$ & $30.4$ & $7.2$ & $27.4$ \\
\midrule
\ourmethodshort{} & $\mathbf{56.0}$ & $\mathbf{24.0}$ & $\mathbf{40.6}$ & $\mathbf{11.8}$ & $\mathbf{33.1}$ \\
\bottomrule
\end{tabular}
\end{table}
\endgroup

\subsection{Effect of \ourmethodshort{} on bias and variance}\label{subsec:analysis}

\secref{subsec:attention-analysis} shows that the gain comes from masking the task-relevant regions. A natural question arises: why does contrasting the base policy with the masked policy improve action generation? 

\begingroup
\widowpenalty=10000
\displaywidowpenalty=10000
\brokenpenalty=10000

\vspace{5pt}
\noindent\textbf{\ourmethodshort{} reduces the bias and the variance of the plans.} For a fixed
observation, different noise initializations reveal the range of plans
the policy can generate, and comparing base and guided plans from the
same initializations shows how \ourmethodshort{} changes this distribution. We
describe the change with two quantities: the variance of the planned
gripper endpoints across initializations, and their bias, the distance
from their center to the task-relevant object. \ourmethodshort{} shifts the
plans toward the target and reduces their spread
(Fig.~\ref{fig:denoising}). Relative to the base policy, \textbf{\ourmethodshort{}
reduces the variance by approximately $49\%$ and the squared bias by
approximately $9\%$} (geometric mean over observations across all $120$
tasks).
The guided plans are therefore both closer to the object and more
consistent across initializations.

\begin{figure*}[t]
    \centering
    \hspace*{12pt}%
    \includegraphics[width=0.95\textwidth, trim=4pt 106pt 4pt 56pt, clip]{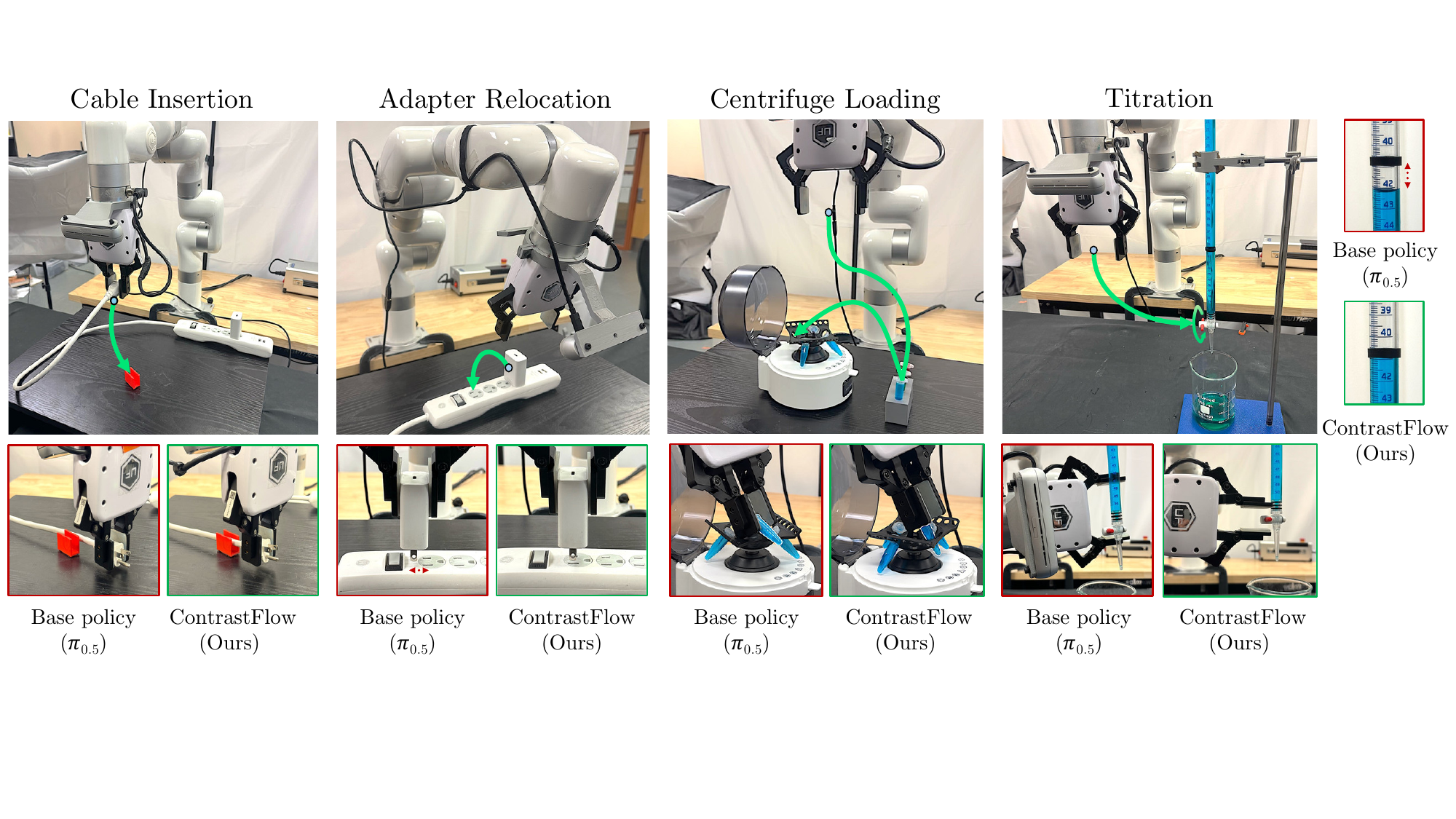}
    
    \caption{\textbf{Four real-world tasks, each requiring precision and fine alignment.}
    The robot inserts a cable into its manager, moves an adapter to a new outlet, seats a test tube in the centrifuge rotor, and stops a titration at a marked liquid level.
    Top: task setups and gripper trajectories (green). Bottom: the final alignment of the base policy (red) and \ourmethodshort{} (green), with the final liquid level in Titration on the right, highlighting \ourmethodshort{}'s improved precision.}
    \label{fig:realworld-tasks}
\end{figure*}

\vspace{5pt}
\noindent\textbf{The lower bias and the lower variance of \ourmethodshort{} each raise success.}
As we observed in Fig.~\ref{fig:denoising} and the previous paragraph, \ourmethodshort{} reduces the variance and the bias of the plans generated from different noise initializations.
Here, we quantify the effect of this reduction on task success when the robot executes these plans from the same initial state.
In Fig.~\ref{fig:study-spread-performance}, we fix one initial state for each task and run each policy with $32$ noise initializations.
\ourmethodshort{} raises the success of $\pi_{0.5}$ from $25.6\%$ to $31.0\%$.
Next, we isolate the effect of the lower bias and the lower variance.
The bias depends only on the center of the plans.
Shifting all plans by the same offset moves this center, and thus the bias, but leaves their variance in action space unchanged.
In Tab.~\ref{tab:centre-distribution-ablation}, we shift the executed plan of each policy at every replanning step by the offset between the $\pi_{0.5}$ and \ourmethodshort{} centers.
We estimate this offset from plans that both policies generate with the same noise initializations (App.~\ref{app:contraction-translation}).
\emph{Shifted $\pi_{0.5}$} moves its plans to the \ourmethodshort{} center, so it has the lower bias of \ourmethodshort{} and the variance of $\pi_{0.5}$.
\emph{Shifted \ourmethodshort{}} moves its plans to the $\pi_{0.5}$ center, so it has the bias of $\pi_{0.5}$ and the lower variance of \ourmethodshort{}.
\emph{Shifted $\pi_{0.5}$} reaches $30.8\%$ and \emph{Shifted \ourmethodshort{}} reaches $30.0\%$, both between $\pi_{0.5}$ ($27.1\%$) and \ourmethodshort{} ($33.7\%$) in \tabref{tab:main}.
Thus, the gain of \ourmethodshort{} over $\pi_{0.5}$ comes from both its lower bias and its lower variance.

\begingroup\setlength{\intextsep}{6pt plus 3pt}
\begin{table}[H]
\centering
\scriptsize
\caption{Success (\%) when the plan center and the plan spread are each taken from $\pi_{0.5}$ or \ourmethodshort{}. A shifted policy moves its plans to the center of the other policy.}
\label{tab:centre-distribution-ablation}
\setlength{\tabcolsep}{4pt}
\begin{tabular*}{\linewidth}{@{\extracolsep{\fill}}lccc@{}}
\toprule
Method & Plan center (bias) & Plan spread (variance) & Success (\%) \\
\midrule
$\pi_{0.5}$ & $\pi_{0.5}$ & $\pi_{0.5}$ & $27.1$ \\
\midrule
\emph{Shifted $\pi_{0.5}$} & \ourmethodshort{} & $\pi_{0.5}$ & $30.8$ \\
\emph{Shifted \ourmethodshort{}} & $\pi_{0.5}$ & \ourmethodshort{} & $30.0$ \\
\midrule
\ourmethodshort{} & \ourmethodshort{} & \ourmethodshort{} & $\mathbf{33.7}$ \\
\bottomrule
\end{tabular*}
\end{table}
\endgroup

\noindent\textbf{Why does the variance fall?}
When we evaluate the original and masked predictions at the same noisy chunk, they vary across the sampled plans in nearly the same direction: after subtracting each set's own mean, their estimates of the final
plan have a median cosine similarity of $0.94$ halfway through
generation. They differ in how
strongly they follow the noise. For a sample whose noisy chunk deviates
from the mean over all samples, the masked estimate responds about $12\%$ more
strongly to that deviation than the original estimate. Because the two
predictions point in nearly the same direction, subtracting the masked one removes part of their shared variation and pulls the samples closer together at each step. The effect compounds
over the steps: as guidance changes the chunks, the masked estimate responds even more strongly than the original one.
Details are in App.~\ref{app:contraction-response} and~\ref{app:contraction-accumulation}.

\par\endgroup

\begin{table*}[t]
\centering
\caption{Real-world success rates (\%) with $\pi_{0.5}$~\cite{intelligence2025pi05}.
\ourmethodshort{} achieves the highest overall success on all four tasks; on
the Cable Insertion target shifts, it raises success from $0\%$ to $70\%$.
Every $\pm$ is the binomial standard error.}
\label{tab:realworld}
\footnotesize
\setlength{\tabcolsep}{4pt}
\renewcommand{\arraystretch}{1.0}
\resizebox{\textwidth}{!}{%
\begin{tabular}{l*{4}{c}c*{4}{c}c*{4}{c}c*{4}{c}}
\toprule
\multirow{2}{*}{\textbf{Method}}
& \multicolumn{4}{c}{\small Cable Insertion}
& & \multicolumn{4}{c}{\small Adapter Relocation}
& & \multicolumn{4}{c}{\small Centrifuge Loading}
& & \multicolumn{4}{c}{\small Titration} \\
\cmidrule(lr){2-5}
\cmidrule(lr){7-10}
\cmidrule(lr){12-15}
\cmidrule(l){17-20}
& {\scriptsize\shortstack{Small\\rotation}}
& {\scriptsize\shortstack{Large\\rotation}}
& {\scriptsize\shortstack{Target\\shift}}
& \textbf{Overall}
& & {\scriptsize\shortstack{Short\\transfer}}
& {\scriptsize\shortstack{Medium\\transfer}}
& {\scriptsize\shortstack{Long\\transfer}}
& \textbf{Overall}
& & {\scriptsize\shortstack{Top\\slot}}
& {\scriptsize\shortstack{Middle\\slot}}
& {\scriptsize\shortstack{Bottom\\slot}}
& \textbf{Overall}
& & {\scriptsize Default}
& {\scriptsize\shortstack{Height\\shift}}
& {\scriptsize\shortstack{Stand\\shift}}
& \textbf{Overall} \\
\midrule
Base policy
& 0 & 50 & 0 & 25.0\,$\pm$\,4.8
& & 10 & 20 & 30 & 20.0\,$\pm$\,6.3
& & 30 & 5 & 60 & 25.0\,$\pm$\,6.8
& & 30 & 5 & 10 & 11.7\,$\pm$\,4.1 \\

PCD~\cite{wu2025pcd}
& 0 & \textbf{83} & 60 & 63.8\,$\pm$\,5.4
& & 40 & 30 & 30 & 32.5\,$\pm$\,7.4
& & 40 & 0 & 50 & 22.5\,$\pm$\,6.6
& & 40 & 30 & 27 & 30.0\,$\pm$\,5.9 \\

TAG~\cite{zhou2026tag}
& \textbf{80} & 60 & 0 & 40.0\,$\pm$\,5.5
& & 40 & 20 & 30 & 27.5\,$\pm$\,7.1
& & 50 & 10 & 50 & 30.0\,$\pm$\,7.2
& & 10 & 0 & 27 & 15.0\,$\pm$\,4.6 \\

\cmidrule{1-20}
\rowcolor{oursgreen}\textbf{\ourmethodshort{}}
& 60 & \textbf{83} & \textbf{70} & \textbf{75.0\,$\pm$\,4.8}
& & \textbf{60} & \textbf{65} & \textbf{60} & \textbf{62.5\,$\pm$\,7.7}
& & \textbf{60} & \textbf{55} & \textbf{70} & \textbf{60.0\,$\pm$\,7.7}
& & \textbf{70} & \textbf{35} & \textbf{53} & \textbf{50.0\,$\pm$\,6.5} \\

\bottomrule
\end{tabular}%
}
\end{table*}

\section{Real-World Experiments}\label{sec:realworld-experiments}
Next, we test \ourmethodshort{} on a physical robot. In the real world, in addition to distribution shifts, fine-grained manipulation poses another significant challenge to imitation learning: the precise final alignment is only a short segment of a typical demonstration, so it receives little of the training loss and is imitated less accurately, although a small error there can cause failure~\citep{ciftci2026scrim,liu2026perfect}. We therefore evaluate \ourmethodshort{} on a 7-DoF UFactory xArm7 robot in four tasks that each end in fine closed-loop alignment (\figref{fig:realworld-tasks}): Cable Insertion, Adapter Relocation, Centrifuge Loading, and Titration. Cable Insertion and Adapter Relocation are contact-rich insertion tasks, in which the robot seats a cable in the channel of a cable manager or plugs a two-prong adapter into a different outlet. Centrifuge Loading and Titration are laboratory tasks, in which the robot seats a 1.5\,mL tube in a centrifuge rotor or turns a burette stopcock to dispense liquid and stop at a marked level. \figref{fig:realworld-tasks} shows the task setups. 

\vspace{5pt}
\noindent\textbf{Implementation details.} On the real robot,
\ourmethodshort{} guides with $\omega=1$ and masks the top $\rho=10\%$ of
visual tokens. For faster inference, we build the mask from the attention
of the previous replanning step (as it changes little between consecutive
steps), so the original and masked predictions run together in one batched
pass rather than sequentially. Data collection and training are detailed in App.~\ref{app:implementation}, and App.~\ref{app:analysis} presents additional analysis.

\begin{figure}[t]
    \centering
    \includegraphics[width=\linewidth, trim=1pt 180pt 0pt 0pt, clip]{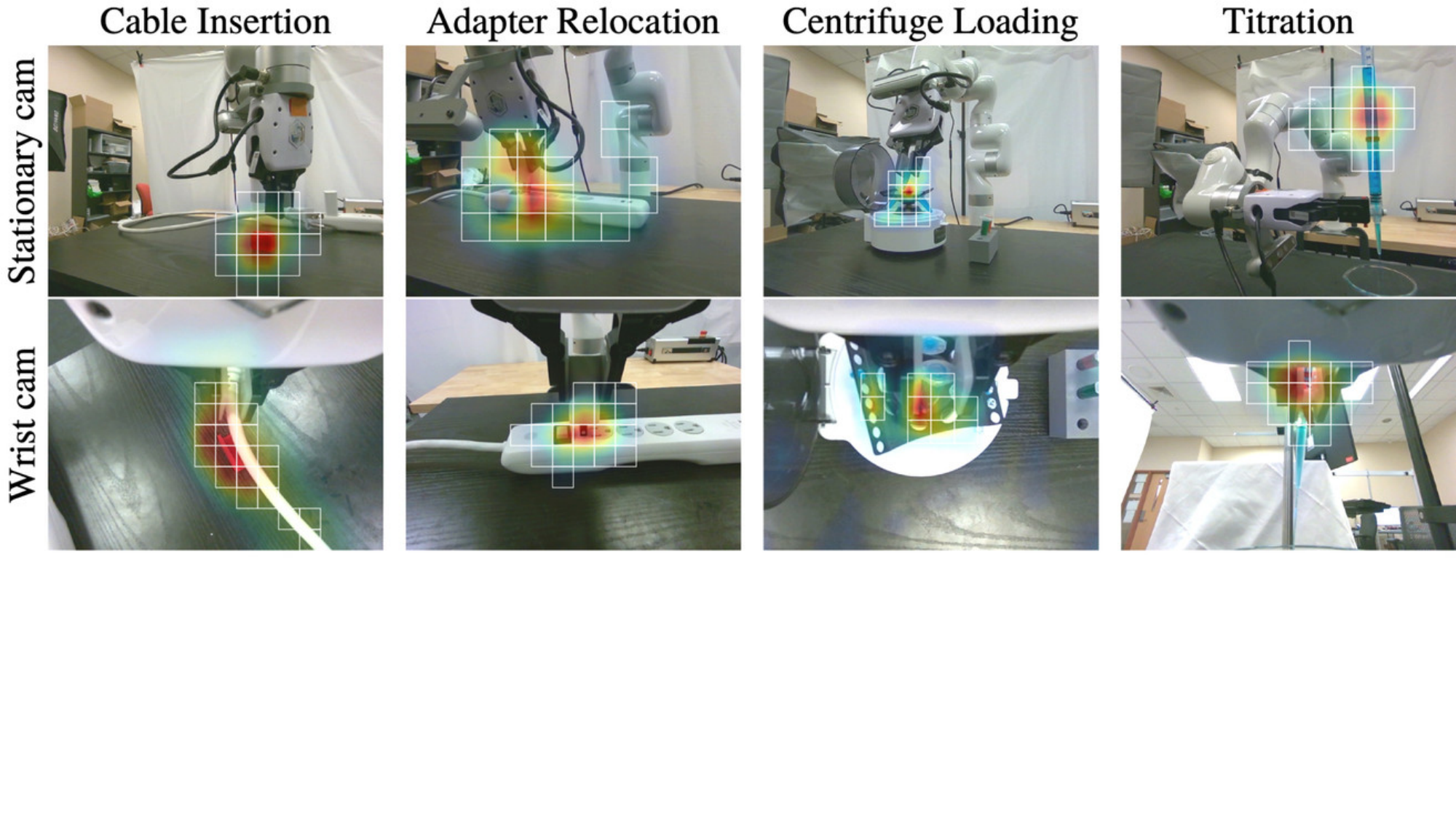}
    \caption{Text-to-vision attention of the frozen $\pi_{0.5}$ policy on the four
    real-world tasks, from the stationary (top) and wrist (bottom) cameras.}
    \label{fig:realworld-attention}
\end{figure}

\vspace{5pt}
\noindent\textbf{Results.} \tabref{tab:realworld} compares \ourmethodshort{} with the base policy and two prior methods, PCD and TAG. \ourmethodshort{} substantially outperforms all three and achieves the highest overall success on all four tasks. On every task, it more than doubles the success of the base policy, for example from $20.0\%$ to $62.5\%$ on Adapter Relocation. This result is further supported by \figref{fig:realworld-attention}, where the text-to-vision attention of the base policy is localized on the objects involved in the alignment. \ourmethodshort{} acts on this attention, which helps with the fine-grained alignment. The bottom row of \figref{fig:realworld-tasks} shows common errors of the base policy at the final alignment, along with the precise alignment of \ourmethodshort{}.

\vspace{5pt}
\noindent\textbf{Cable Insertion.}
Holding the cable, the robot must seat it in the channel of a printed cable manager and release it below the channel walls. The cable is only 3\,mm narrower than the channel, so it
must be aligned precisely, and its curvature makes this harder. We
place the manager in seven arrangements: five demonstrated poses that vary
its position and orientation, grouped by the wrist rotation they require
(\emph{Small rotation} and \emph{Large rotation}), and two
out-of-distribution (OOD) placements that relocate it to unseen positions
(\emph{Target shift}).
\ourmethodshort{} raises success from $25.0\%$ to $75.0\%$ over $80$ trials per method
(\tabref{tab:realworld}), and from $0\%$ to $70\%$ on the target shifts,
where the base policy still aims at the demonstrated positions. The results
indicate that \ourmethodshort{} adapts both the approach and the
alignment to where the manager is (App.~\ref{app:analysis}).

\vspace{5pt}
\noindent\textbf{Adapter Relocation.}
The robot must grasp a two-prong adapter, extract it from a power strip,
and fully insert both pins into a different outlet. Both pins must line up
with their slots and enter together, and insertions of this kind are usually
solved with force or tactile
feedback~\citep{inoue2017deep,lee2019making,xu2019compare,zhang2025elucidating,yu2025forcevla},
which our robot does not have. The adapter starts in one of three outlets and
moves to the same target outlet (\emph{Short}, \emph{Medium}, and \emph{Long
transfer}); all three are demonstrated, so this task isolates precision.
\ourmethodshort{} raises success from $20.0\%$ to $62.5\%$ over $40$ trials per method
(\tabref{tab:realworld}) and improves every transfer. The results indicate
that following the attended evidence lets a vision-only policy complete
insertions that usually rely on force sensing.

\vspace{5pt}
\noindent\textbf{Centrifuge Loading.}
The robot must pick the 1.5\,mL tube whose colour the instruction names from a
holder of three tubes and seat it in an eight-hole centrifuge rotor, in the
opening that completes a counterbalanced arrangement with the preloaded tubes.
The small tube can pivot in the gripper, and a tilted approach catches the
rotor rim instead of seating the tube. The rotor turns, so we test five
orientations that each place the required opening elsewhere, and pick the tube
either from the demonstrated outer slots or from the unseen middle slot
between two other tubes (OOD). \ourmethodshort{} raises success from $25.0\%$
to $60.0\%$ over $40$ trials per method (\tabref{tab:realworld}): from $45\%$ to $65\%$ in the demonstrated slots and from $5\%$ to $55\%$ in the unseen middle slot. The results indicate that \ourmethodshort{} both finds the named tube in
a new position and seats it where the rotor requires.

\begin{table}[t]
\centering
\caption{\ourmethodshort{} improves success on both Cable Insertion
and Adapter Relocation across all four additional policies. Values are overall
real-world success rates (\%).}
\label{tab:realworld-backbones-overall}
\scriptsize
\setlength{\tabcolsep}{4pt}
\renewcommand{\arraystretch}{1.12}
\begin{tabular}{llcc}
\toprule
\textbf{Method}
& \textbf{Architecture}
& \shortstack{Cable\\Insertion}
& \shortstack{Adapter\\Relocation} \\
\midrule
Qwen-GR00T~\cite{community2026starvla} & VLM+DiT & 17.1 $\pm$ 6.4 & 0.0 $\pm$ 0.0 \\
\rowcolor{oursgreen}
\ourmethodshort{} (Qwen-GR00T) & VLM+DiT & \textbf{40.0 $\pm$ 8.3} & \textbf{43.3 $\pm$ 9.0} \\
\midrule
Cosmos3-Edge~\cite{nvidia2026cosmos3} & WAM & 34.3 $\pm$ 8.0 & 20.0 $\pm$ 7.3 \\
\rowcolor{oursgreen}
\ourmethodshort{} (Cosmos3-Edge) & WAM & \textbf{54.3 $\pm$ 8.4} & \textbf{50.0 $\pm$ 9.1} \\
\midrule
Anchor-Align~\cite{dalal2026anchoralign} & VLA & 40.0 $\pm$ 8.3 & 33.3 $\pm$ 8.6 \\
\rowcolor{oursgreen}
\ourmethodshort{} (Anchor-Align) & VLA & \textbf{68.6 $\pm$ 7.8} & \textbf{56.7 $\pm$ 9.0} \\
\midrule
MolmoAct2~\cite{fang2026molmoact2} & VLA & 60.0 $\pm$ 8.3 & 40.0 $\pm$ 8.9 \\
\rowcolor{oursgreen}
\ourmethodshort{} (MolmoAct2) & VLA & \textbf{88.6 $\pm$ 5.4} & \textbf{63.3 $\pm$ 8.8} \\
\bottomrule
\end{tabular}
\end{table}

\vspace{5pt}
\noindent\textbf{Titration.}
The robot must grasp and turn the stopcock of a clamped burette to dispense
liquid, aiming to stop at a marked level. The stopcock hub is only about
12\,mm wide, so the grasp must be centered and deep enough to stay secure while
turning; an off-center or shallow grasp slips or displaces the valve. We test
six demonstrated arrangements: the nominal setup, the burette raised by 2 or
4\,cm (\emph{Height shift}), and the stand moved to three other positions
(\emph{Stand shift}), each changing the reach and grasp alignment. A trial
succeeds when the robot opens the valve and dispenses without losing the
grasp. \ourmethodshort{} raises success from $11.7\%$ to $50.0\%$ over $60$
trials per method (\tabref{tab:realworld}) and lowers the mean squared error
of the stopping level on successful trials from $3.0$ to $2.5$\,mL$^2$
(App.~\ref{app:realworld-results}), so it also dispenses more accurately. The
results indicate that \ourmethodshort{} keeps the grasp centered on a small target that moves.

\vspace{5pt}
\noindent\textbf{\ourmethodshort{} generalizes across models and architectures.}
\tabref{tab:realworld-backbones-overall} applies \ourmethodshort{} to four
further policies on Cable Insertion and Adapter Relocation, which cover three
architectures (Sec.~\ref{sec:related}). MolmoAct2 is a
VLA model like $\pi_{0.5}$. Cosmos3-Edge is a
world action model: a single DiT generates future
video frames together with the robot's actions. Qwen-GR00T (VLM+DiT) pairs a
Qwen VLM with a separate DiT action expert (no pre-training). Anchor-Align~\cite{dalal2026anchoralign} is a VLA finetuned with representation anchoring and language-action alignment. For all four, \ourmethodshort{}
masks the visual tokens that the instruction attends to and amplifies the
resulting contrast in the action generator. Across all four
policies and both tasks, it consistently improves success by $20$--$43\%$. The results show \ourmethodshort{} transfers across architectures.

\begin{figure}[t]
    \centering
    \includegraphics[width=\linewidth]{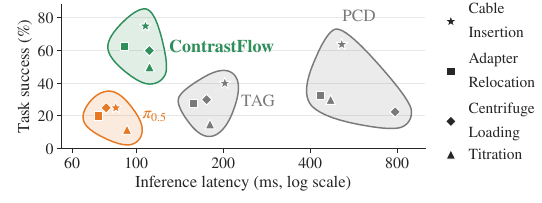}
    \caption{Task success versus inference latency (log scale) on the four real-world tasks; each cluster is one method.}
    \label{fig:efficiency}
    \vspace{-10pt}
\end{figure}

\vspace{5pt}
\noindent\textbf{\ourmethodshort{} adds little inference cost.}
\figref{fig:efficiency} compares success and inference latency on the four
real-world tasks. \ourmethodshort{} achieves the highest success with latency
close to that of the base $\pi_{0.5}$, while TAG and PCD are slower, PCD by
several times, and less successful. The low cost comes from the
implementation. Reading the text-to-vision attention normally rules out fused
attention kernels; we extract the attention scores with a custom Triton
kernel, so the rest of the forward pass keeps FlashAttention. \ourmethodshort{} is the most successful and adds little latency to the base $\pi_{0.5}$, while PCD and TAG are much slower.

\section{Conclusion}
Generalist robot policies already localize the action-relevant visual regions, yet their generated actions remain under-conditioned on those regions. \ourmethodshort{} contrasts the policy's prediction with one where high-attention visual regions are masked, shifting action plans toward the target (reducing their bias) and concentrating them around it (reducing their variance), without additional training or auxiliary models. It consistently improves every policy we evaluate, from unseen tasks in simulation to fine alignment on a physical robot, demonstrating that a policy's own attention provides a readily available signal for grounding its actions.

\section{Acknowledgement}

We thank Progyan Das, Shivansh Patel, Shubhang Bhatnagar, and  Zhenyang Feng for fruitful discussions. This research is based upon work supported by NSF grant CCF-2348624. This work also received support from the School of ICS at UC Irvine. This research also used the DeltaAI advanced computing and data resource, which is supported by the National Science Foundation under award OAC 2320345 and the State of Illinois. DeltaAI is a joint effort of the University of Illinois Urbana-Champaign and its National Center for Supercomputing Applications. 

{
    \small
    \bibliographystyle{ieeenat_fullname}
    \bibliography{references}
}

\end{document}